\documentclass[letterpaper,journal]{IEEEtran}

\usepackage{amsmath,amssymb}
\usepackage{algorithm}
\usepackage{algorithmic}
\usepackage{array}
\usepackage{booktabs}
\usepackage{cite}
\usepackage{graphicx}
\usepackage{multirow}
\usepackage{url}
\usepackage{xcolor}
\usepackage{tabularx}
\usepackage[hidelinks,implicit=false]{hyperref}

\newcolumntype{Y}{>{\raggedright\arraybackslash}X}

\newcommand{\ana}{AnaGlyph}
\newcommand{\topotok}{\texttt{[TOPO]}}
\newcommand{\etal}{\textit{et al.}}

\makeatletter
\def\@IEEEpubidpullup{0pt}
\def\ps@IEEEtitlepagestyle{%
  \def\@oddhead{\smash{\raisebox{6pt}{\parbox[t]{\textwidth}{\footnotesize\noindent\@IEEEpubid}}}\hfil}%
  \let\@evenhead\@oddhead
  \let\@oddfoot\@empty
  \let\@evenfoot\@empty}
\makeatother

\IEEEaftertitletext{\vspace{-2\baselineskip}}

\begin{document}

\title{AnaGlyph: Contrastive Representation Learning for a Topology-Aware LLM on Analog Circuit Netlists}

\author{Mohsen Ahmadzadeh$^{*}$, Jiaqi Wang$^{*}$, Georges Gielen\\
\textit{ESAT-MICAS, KU Leuven, 3001 Leuven, Belgium}\\
\{mohsen.ahmadzadeh, jiaqi.wang, georges.gielen\}@kuleuven.be}

\markboth{IEEE Transactions on Computer-Aided Design of Integrated Circuits and Systems, Author Accepted Manuscript}%
{Ahmadzadeh \MakeLowercase{\etal}: AnaGlyph}

\IEEEpubid{\textbf{Author accepted manuscript.} The published article is available on IEEE Xplore in Early Access: M.~Ahmadzadeh, J.~Wang, and G.~Gielen, ``AnaGlyph: Contrastive Representation Learning for a Topology-Aware LLM on Analog Circuit Netlists,'' \textit{IEEE Transactions on Computer-Aided Design of Integrated Circuits and Systems}, early access, Dec.~2026, doi:~\href{https://doi.org/10.1109/TCAD.2026.3765885}{\textcolor{blue}{10.1109/TCAD.2026.3765885}}.\\[2pt]
\copyright~2026 IEEE. Personal use of this material is permitted. Permission from IEEE must be obtained for all other uses, in any current or future media, including reprinting/republishing this material for advertising or promotional purposes, creating new collective works, for resale or redistribution to servers or lists, or reuse of any copyrighted component of this work in other works.}

\maketitle
\begingroup
\renewcommand\thefootnote{}
\footnotetext{$^{*}$Equal contribution.}
\endgroup
\vspace{-1.2em}

\begin{abstract}
LLM-based analog EDA can support many tasks, such as netlist generation, documentation, retrieval, correction, and sizing-oriented design support, but it is blocked by a representation mismatch: the functional meaning of a SPICE-native netlist is carried by topology and device roles, whereas a generic language model represents the netlist primarily as a token sequence. This problem is aggravated by the scarce availability of often proprietary, and weakly standardized analog netlist data across SPICE dialects, naming conventions, formatting styles, and tool flows. Benign edits such as renaming devices or shuffling lines can radically change the surface text while preserving the underlying circuit, whereas small local edits such as opens, shorts, polarized pin swaps, or device mutations can preserve the textual similarity yet destroy the connectivity.
\ana{} adapts a Qwen3-14B decoder operating on native SPICE netlists using topology contrastive learning, netlist--text alignment, and response-only language modeling. Contrastive training brings topology-preserving views together and separates unrelated circuits and topology-breaking variants. The corpus comprises 1{,}045 circuit records expanded into approximately 58k contrastive views and 8k text artifacts. Under a common evaluation protocol, \ana{} improves topology-equivalence $F_1$ from 10.8\% to 62.9\%, intent-retrieval R@1 from 12.4\% to 35.8\%, and NetlistQA reliable accuracy from 65.9\% to 83.7\% relative to response-only supervised fine-tuning (SFT).
Under matched verification on sixteen circuit families represented in the training data, generation pass@1 increases from 40.3\% for SFT to 57.8\% for \ana{}. A focused evaluation of legal functional changes achieves 21/24 correct pair rankings, while independently authored questions yield 79.2\% reliable accuracy versus 64.6\% for SFT. These results demonstrate the benefits of topology-aware supervision within the evaluated backbone and circuit distribution.
\end{abstract}


\section{Introduction}
LLM-based methods are gaining large traction in analog and mixed-signal (AMS) design for drafting simulator-ready SPICE or Verilog-A descriptions, explaining circuit operation, retrieving reusable topologies, debugging simulator errors, proposing netlist corrections, and supporting circuit sizing flows. These capabilities are attractive because many AMS design steps in practice today remain highly manual, knowledge-intensive, and simulation-in-the-loop despite decades of analog CAD research \cite{gielen_rutenbar_2000,autockt,gielen2025brief}. The central artifact in these workflows is still the netlist \cite{spice}, exchanged among designers, simulators, sizing tools, and verification scripts for topology reuse, variant comparison, regression debugging, correction, and generation.

This makes the wide range of topology representations a central challenge for generic language models. Native circuit netlists are expressed as token sequences, but their meaning is defined by the connectivity and device roles. Superficial edits such as node renamings, line permutations, or pin-list formattings preserve topology while radically changing the surface form. Conversely, small local edits such as polarized pin swaps, net shorts and opens, or device mutations can keep a high lexical overlap yet fully break the functionality. An LLM that confuses these cases cannot be trusted for topology-aware retrieval, netlist review, debugging, correction, or simulation-ready generation. The problem is aggravated as analog netlist data are scarce, often proprietary, and not standardized across SPICE dialects, tool flows, and practical deployments that require compact local models operating on private netlist artifacts.

\begin{figure*}[!t]
\centering
\includegraphics[width=0.95\textwidth]{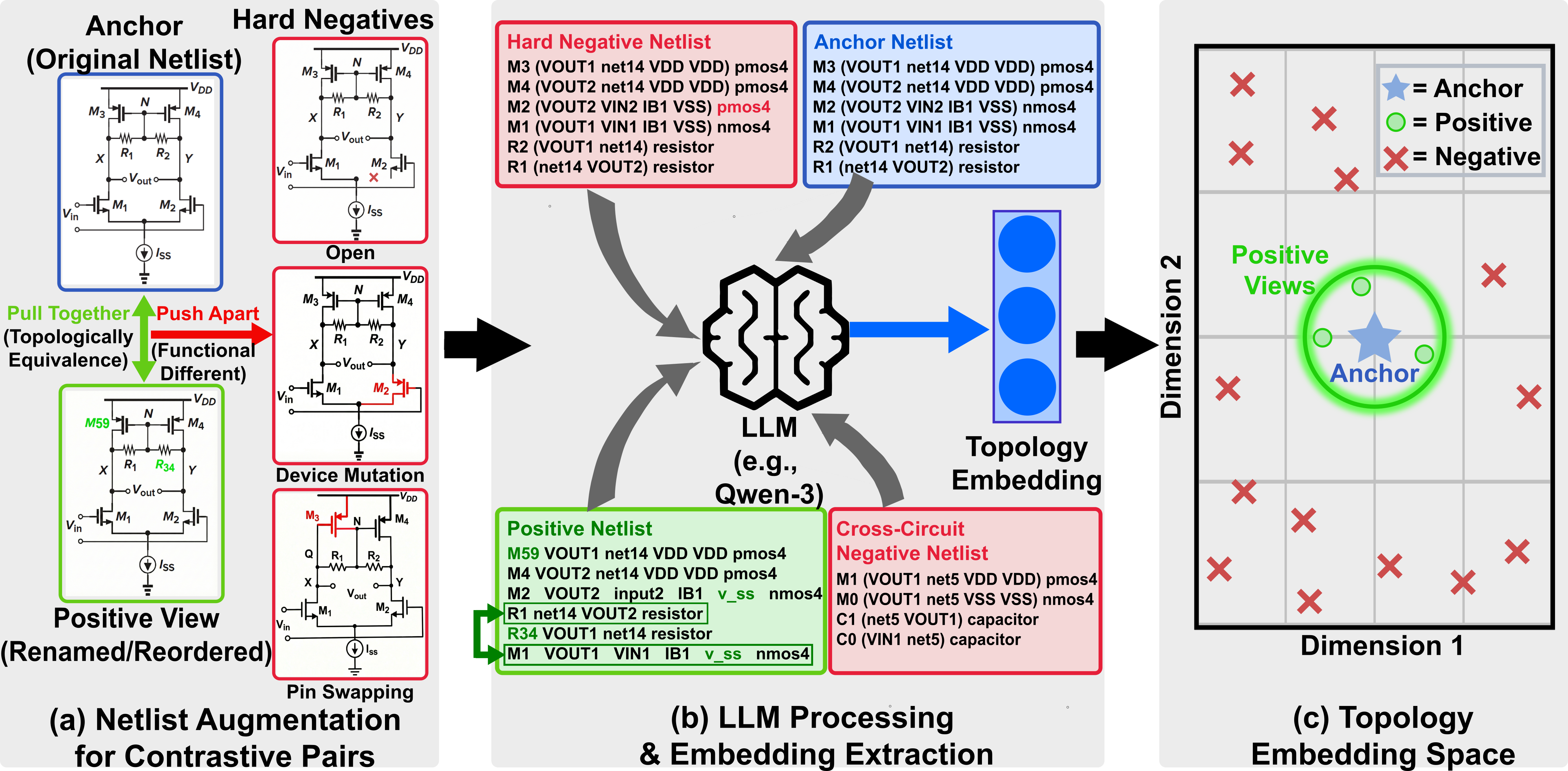}
\caption{Contrastive topology learning from text-native netlists. (a) Netlist augmentation creates topology-preserving positive views through benign rewrites and topology-breaking hard negatives through local circuit corruptions. (b) The LLM processes these anchor, positive, and negative netlists and extracts a topology embedding. (c) Training pulls the positive views toward the anchor while pushing the cross-circuit and hard-negative examples away, so that the embedding contracts syntax variants while remaining sensitive to connectivity-breaking edits.}
\label{fig:overview}
\end{figure*}

Once a netlist has been parsed into a circuit graph, graph isomorphism and learned graph encoders can compare the topology explicitly. They do not, however, remove the above blockage for LLM-based analog EDA. To be effective for AMS EDA tasks, the LLM should embed the full circuit knowledge in its LLM parameters. Without this, the LLM will not be able to properly reason about the nodes, blocks, and connections of the circuit, nor will it be able to correctly generate a netlist. Coupling a graph encoder to an LLM, for example through CLIP-style \cite{clip} graph--text alignment could be a valid multi-modal alternative, but it requires a parser, graph schema, graph encoder, and graph-to-decoder interface; the development and adaptability of these are non-trivial and adds extra computational overhead into the flow for each usage inference. We therefore focus on transferring the topology understanding directly into the compact text-native decoder LLM used throughout our EDA workflows.

Several recent directions solve complementary pieces of this problem. Graph-based encoders for analog EDA such as CktGNN \cite{cktgnn}, analog GNN pretraining \cite{pretrain_gnn_analog}, and graph or GIN-based contrastive methods \cite{dice,gin,graphcl} learn strong circuit representations for graph-native tasks. Topology synthesis methods, such as LaMAGIC \cite{lamagic} and AnalogGenie \cite{analoggenie,analoggenie_lite}, generate circuit structures through hand-designed graph-to-sequence encodings. In parallel, LLM-based tools such as AnalogCoder \cite{analogcoder} and AnaFlow \cite{anaflow}, as well as data-centric fine-tuning frameworks such as MASALA-CHAI \cite{masala}, target tasks such as simulator-code generation, explainable sizing workflows, operating-point reasoning, and analog design-data construction. What remains unresolved is how to transfer stable topology understanding into the same pretrained decoder that performs such language-facing netlist understanding-based tasks.

To achieve this, we propose \textbf{\ana{}}, a lightweight extension to causal LLM fine-tuning that learns topology-aware representations directly from netlist texts (Fig.~\ref{fig:overview}). We append a single \topotok{} token to each netlist and use its final hidden state as a topology embedding, trained with supervised contrastive learning using (i) topology-preserving positives, (ii) cross-circuit negatives sampled from different circuits, and (iii) hard negatives that minimally perturb text while changing topology through device mutations, shorts and opens, or polarized pin swaps.

Topology embeddings alone are not sufficient: a netlist-facing LLM-based EDA tool must also be able to explain and reason in human terms \cite{pan2025survey}. We therefore have built a textbook-grounded netlist--article corpus by retrieving relevant passages from textbooks and expanding them into structured explanation artifacts, hundreds of which are expert-verified and used to align netlists with derivation-first explanations. Finally, we preserve prompt-driven controllability via response-only causal language model training on netlist question answering, netlist corrections, and circuit synthesis tasks. We evaluate \ana{} on the tasks of topology-equivalence classification, topology-aware retrieval, circuit understanding, and valid simulation-ready netlist generation.

Our main contributions are:
\begin{itemize}
\item \textbf{Text-native topology learning:} we introduce a contrastive framework that adapts a causal LLM to encode connectivity directly from raw netlist text by training using topology-preserving positives, cross-circuit negatives, and topology-breaking hard negatives.
\item \textbf{Topology-semantics alignment:} we use a dedicated \topotok{} token and multi-task training to bridge circuit topology with natural-language design intent and explanation, enabling text-to-netlist retrieval from designer-facing queries.
\item \textbf{Textbook-grounded reasoning data and NetlistQA:} we curate an expert-verified netlist--text corpus and derive NetlistQA (Netlist Question Answering), a benchmark that penalizes naming-reliant models by evaluating each question as an original, scrambled, and anonymized triplet, with reliable accuracy counted only when all three answers are correct.
\item \textbf{Unified evaluation of practical downstream use:} we evaluate the same adapted Qwen3-14B model on topology-equivalence classification, structural and the intent retrieval, question answering, and netlist generation, together with matched same-backbone ablations, structural probes, valid circuit changes, and independently authored questions.
\end{itemize}

Compared with response-only SFT on the same backbone, \ana{} improves the topology-equivalence $F_1$ from 10.8\% to 62.9\%, intent-retrieval R@1 from 12.4\% to 35.8\%, and the NetlistQA reliable accuracy from 65.9\% to 83.7\%. Under matched verification on sixteen circuit families represented in the training, the generation pass@1 increases from 40.3\% to 57.8\%.

The remainder of this paper is organized as follows. Section~II reviews related work. Section~III defines the netlist topology problem and describes the data construction process. Section~IV presents the \ana{} architecture and training objectives. Section~V reports the experimental setup, downstream evaluations, and ablations. Section~VI concludes the paper.

\section{Related Work}
\textbf{Graph Learning for Analog EDA.}
Representation learning for AMS circuits traditionally favors GNNs. CktGNN \cite{cktgnn} uses circuit-specific message passing, analog GNN pretraining learns reusable circuit features from simulation-derived supervision \cite{pretrain_gnn_analog}, while DICE \cite{dice} employs simulation-free contrastive pretraining. More broadly, graph-based contrastive pipelines, including those built on GIN-like encoders \cite{gin,graphcl}, are strong and efficient for graph-only topology tasks. In this paper we use such models as structural references, while targeting a different layer of the EDA stack: a pretrained decoder-only language model (LM) that learns topology-aware embeddings directly from raw netlist texts while remaining language-controllable.

\textbf{Graph-to-Sequence Topology Generation.}
To enable autoregressive synthesis, methods such as LaMAGIC \cite{lamagic} and AnalogGenie \cite{analoggenie,analoggenie_lite} first convert a circuit graph into a prescribed token sequence. This makes graph generation compatible with language-model decoding, but the model then learns from that chosen graph-to-sequence representation rather than from the native circuit netlist itself. \ana{} instead keeps the native netlist interface and learns topology invariance from semantics-preserving rewrites and topology-breaking hard negatives.

\textbf{LLM-Based Assistants for Analog Design.}
Recent LLM-based analog design tools address concrete automation tasks but do not directly solve the netlist representation gap. AnalogCoder \cite{analogcoder} focuses on agentic simulator-code generation, AnalogCoder-Pro \cite{analogcoder_pro} extends this toward multimodal generation and optimization, AnalogSeeker \cite{analogseeker} studies analog-domain foundation-model fine-tuning, AnaFlow \cite{anaflow} targets reasoning-driven explainable sizing while using AnaCraft \cite{anacraft} for sample-efficient PVT-robust sizing optimization, and MASALA-CHAI \cite{masala} addresses data scarcity by constructing a large SPICE netlist dataset with AI-assisted generation and curation. Broader chip-design LLMs and RTL-generation benchmarks \cite{chipnemo,verilogeval,rtlcoder} also show the importance of domain adaptation, supervised fine-tuning (SFT), and executable evaluation in EDA. In contrast, we learn a reusable topology embedding invariant to syntactic perturbations and align it with expert explanations to enable grounded retrieval and reasoning tasks.

\textbf{Contrastive Representation Learning and Invariance.}
We build on principles where augmentation defines invariance \cite{achille_emergence,oord_representation,simclr,supcon,simcse,wang_understanding}. Just as SimCSE \cite{simcse} adapts contrastive learning for sentence embeddings, we define circuit topology via connectivity-preserving transformations: netlist augmentations serve as positives, while cross-circuit samples and topology-breaking corruptions serve as negatives, all within a decoder-only LM. Hard-negative sampling is also known to sharpen contrastive representation learning when the negatives are close to the anchors \cite{hardneg}.

\textbf{Structure-Aware Code Models.}
Models such as CodeBERT \cite{codebert}, GraphCodeBERT \cite{graphcodebert}, UniXcoder \cite{unixcoder}, and ContraCode \cite{contracode,contraclm} incorporate structure during pretraining or use source transformations for functional invariance. \ana{} adapts these ideas to analog topology, where tiny textual edits such as pin swaps can be circuit functionally catastrophic despite having a high lexical overlap.

AnalogGenie \cite{analoggenie,analoggenie_lite} models analog circuits through device-pin graph traversals and next-pin generation. LaMAGIC \cite{lamagic} generates power-converter topologies and selects their duty cycles from predefined options to meet target specifications. \ana{} on the other hand uses native netlist text with a pretrained decoder and learns both topology-sensitive and language-aligned representations alongside response generation. Its distinction lies in the combination of interface, supervision, and multi-task objectives; topology awareness itself is shared with prior work. Table~\ref{tab:prior_methods} summarizes these differences.

\begin{table}[!htbp]
\caption{Comparison with prior circuit-topology-generation methods.}
\label{tab:prior_methods}
\centering
\footnotesize
\setlength{\tabcolsep}{2pt}
\renewcommand{\arraystretch}{1.12}
\begin{tabularx}{\columnwidth}{@{}lYYY@{}}
\toprule
\textbf{Method} & \textbf{Circuit input} & \textbf{Training} & \textbf{Tasks} \\
\midrule
AnalogGenie & Device-pin traversal sequence & Next-pin prediction & Analog topology generation \\
LaMAGIC & Circuit sequence / matrix with specifications & Conditional generation & Power-converter topology generation and duty-cycle selection \\
\textbf{\ana{}} & \textbf{Native SPICE netlist text} & \textbf{Topology contrastive loss, text alignment, response CLM} & \textbf{Equivalence, retrieval, QA, netlist generation} \\
\bottomrule
\end{tabularx}
\end{table}

Quantitative comparisons with prior methods and controlled component ablations will be presented in Section~\ref{sec:experiments}.

\textbf{Concurrent Work.}
Two recent works address related problems from different directions. AnalogRetriever~\cite{analogretriever} embeds SPICE netlists, schematics, and functional descriptions in a shared space for cross-modal circuit retrieval. It encodes schematics and text with a CLIP vision--language model and encodes each netlist, after parsing it into a device--net graph, with a port-aware relational graph convolutional network trained contrastively with hard negatives drawn from similar circuits. \ana{} instead encodes raw netlist text within the same decoder that answers questions and generates netlists, and draws its hard negatives from minimally edited variants of the same anchor circuit. CircuitFormer~\cite{circuitformer} generates analog topologies from natural-language prompts using a compact encoder--decoder Transformer and a graph-based circuit tokenizer that normalizes node identifiers, discards instance names and device values, and merges frequent subcircuits into macro tokens. Its topology awareness is thus built into the tokenized representation, whereas \ana{} retains the native netlist and the pretrained tokenizer and learns topology awareness through its training objectives, supporting equivalence classification, retrieval, question answering, and generation in one model.

\begin{figure}[!t]
\centering
\includegraphics[width=\columnwidth]{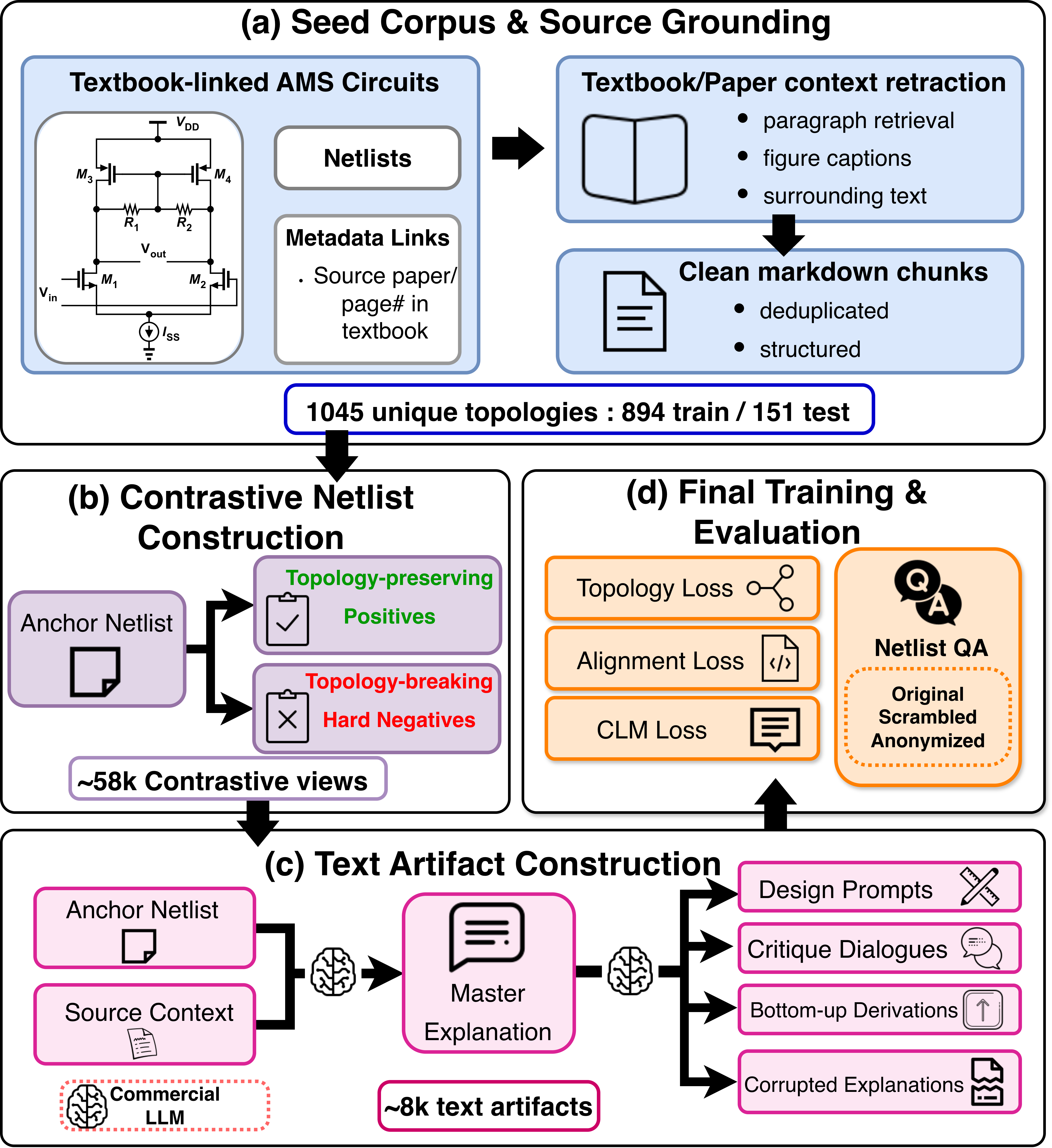}
\caption{The data construction pipeline: textbook-linked seed circuits are grounded in source context, expanded into topology-preserving positives and topology-breaking hard negatives, paired with explanation and prompt artifacts, and then used for topology loss, alignment loss, response training, and NetlistQA evaluation.}
\label{fig:data_making}
\end{figure}

\section{Problem Setup and Data}
This section defines the topology-learning problem, clarifies the role of graph representations in our pipeline, and describes how we construct the contrastive netlist views, paired text artifacts, and NetlistQA benchmarking used for training and evaluation.

\textbf{Netlist formulation and topological semantics.}
We study analog circuits represented as textual netlists $x \in \mathcal{X}$, recognizable by a circuit simulator such as SPICE \cite{spice} or one of its commercial derivations. Although $x$ is a token sequence, it encodes a circuit connectivity structure that can be viewed as a directed multigraph $\mathcal{G}(x)$. We use this graph view as a semantic reference for defining topological equivalence, checking whether generated transformations preserve or break the topology, and for constructing graph-native baselines. The \ana{} model itself, however, is trained and evaluated on native netlist text rather than on graph inputs. Because many surface forms map to the same connectivity, the text-to-graph mapping is many-to-one. We define two netlists $x_i$ and $x_j$ as \emph{topologically equivalent} if there exists a graph isomorphism between $\mathcal{G}(x_i)$ and $\mathcal{G}(x_j)$ that preserves the device types and connectivity. Our goal is to learn a text-native representation that contracts syntax variants of the same topology while remaining sensitive to topology-breaking edits.

\textbf{Learning signals.}
To disentangle topology from syntax, we use four forms of supervision. Positives $\mathcal{P}(x)$, used in the contrastive loss of Section~IV, are topology-preserving views generated by the graph-consistent renaming of nodes and devices, line shuffling, formatting changes, and passive symmetric pin swaps. Cross-circuit negatives are netlists sampled from different anchor circuits, so they teach coarse separation between unrelated designs. Hard negatives, in contrast, are edited variants of the same anchor that intentionally retain high textual overlap while breaking the circuit connectivity through short circuits, open circuits, floating nodes, device mutations, or polarized pin swaps. Thus, cross-circuit negatives ask the model to separate different circuits, whereas hard negatives ask it to detect small local edits that turn an otherwise familiar-looking netlist into a different topology. Finally, paired netlist--text artifacts connect a netlist to design prompts, explanations, step-by-step circuit derivations, and critique dialogues; these pairs provide the positive and negative text examples used by the netlist--text alignment objective in Section~IV.

Our seed corpus is derived from AnalogGenie \cite{analoggenie}, which provides netlists with metadata linking them to circuit occurrences in textbooks and papers. The dataset contains 1{,}045 circuit records, with 894 assigned to training and 151 to testing. Table~\ref{tab:data} summarizes the corpus, while Fig.~\ref{fig:data_making} shows its construction. All generated netlists and text examples stay in the same training or test set as their source circuit. NetlistQA contains 528 questions from 132 test circuits. Each question is evaluated using the original, scrambled, and anonymized netlist.

We have checked circuit IDs and circuit graphs for overlap between the training and test data. Test circuits were not used to train the model, choose a checkpoint, or set the classification threshold. The graph checks ignored net names and included augmented netlists created through renaming, line shuffling, and connectivity edits, as well as the valid functional modifications in Section~\ref{sec:challenge}. We found no matches between the training and test sets.

Circuits in the training and test sets can still belong to the same family or share smaller circuit blocks. All sixteen circuit families in the generation benchmark are present in the training data. The generation results therefore measure the performance on familiar circuit families.

The circuits encompass many different topologies of opamps, comparators, switched-capacitor samplers, oscillators, mixers, and other analog/mixed-signal circuits. Each anchor sample is expanded in two ways. First, we generate netlist-side views by converting between SPICE and Spectre dialects, applying topology-preserving rewrites, and creating topology-breaking hard negatives. This produces approximately 58k contrastive netlist views in total. Second, we generate text-side artifacts, including prompts, explanations, corrupted explanations, and critique dialogues, producing approximately 8k text artifacts. Using the AnalogGenie links, we automatically extract the corresponding source context and convert it into clean markdown chunks.

\begin{table}[!t]
\caption{Statistics and composition of the engineered dataset.}
\label{tab:data}
\centering
\footnotesize
\setlength{\tabcolsep}{4pt}
\begin{tabular}{p{2.55cm}p{4.1cm}}
\toprule
\textbf{Dimension} & \textbf{Value} \\
\midrule
Seed corpus & Textbook-linked AnalogGenie circuits \cite{analoggenie} \\
Circuit records & 1{,}045 \\
Training/test split & 894 / 151 \\
Contrastive views & $\sim$58k total \\
Positive transforms & Renaming, shuffling, formatting, symmetric passive pin swaps \\
Hard negatives & Shorts, opens, floating nodes, device mutations, polarized pin swaps \\
Text artifacts & $\sim$8k prompts, explanations, corruptions, critiques \\
Benchmark protocol & NetlistQA robustness triplets with RA scoring \\
\bottomrule
\end{tabular}
\end{table}

\textbf{Netlist and text artifact construction.}
For each anchor netlist, the views described above are sampled through controlled edits on a parsed netlist representation, i.e., an abstract syntax tree (AST) that records devices, terminals, nets, parameters, and subcircuit structure. The AST lets us apply transformations at the circuit-element level, validate whether the resulting sample preserves or breaks $\mathcal{G}(x)$, and avoid relying on ad hoc string edits when constructing the contrastive sets.

We used Gemini 3 Pro Preview (\texttt{gemini-3-pro-preview}) to generate the main circuit explanations, the clean and corrupted (i.e. deliberately incorrect) explanations used for alignment training, and the multiple-choice questions. The questions were based on each circuit and its explanations, and the same Gemini 3 Pro Preview model was used to filter them. Circuit experts manually checked the questions and their reference answers for correctness. Python scripts created the scrambled and anonymized netlists while keeping the circuit connections unchanged.

Training and test circuits are separate, but using the same model to write training explanations and test questions may introduce similar wording and question styles. We therefore also evaluate on a separate set of independently written questions.

The main explanation follows the circuit's source textbook or paper context. A bottom-up derivation is a step-by-step reasoning trace from device terminals, bias paths, and local connections to circuit function and design intent. For netlist--text alignment, we use clean explanations as positive examples and corrupted explanations as hard negatives.
The generated artifacts also provide prompt--response examples for the response-only language modeling.

We compared all 1{,}788 clean/corrupted explanation pairs in the training data: 894 top-down and 894 bottom-up pairs. We counted characters directly from the stored text and tokens using the Qwen tokenizer, without adding special tokens or shortening the text. We measured text differences using the Levenshtein edit distance~\cite{levenshtein1966}: the fewest insertions, deletions, or replacements needed to turn one explanation into the other. For each pair, we expressed this count as a percentage of the longer explanation's length, then averaged these percentages.

\begin{table}[!htbp]
\caption{Differences between clean and corrupted training explanations. Lengths are averaged over 894 pairs of each type; edit distances are normalized by the longer explanation.}
\label{tab:text_corruptions}
\centering
\footnotesize
\setlength{\tabcolsep}{2pt}
\renewcommand{\arraystretch}{1.12}
\begin{tabularx}{\columnwidth}{@{}Ycccc@{}}
\toprule
\textbf{Type} & \shortstack{\textbf{Characters}\\\textbf{clean / corrupt}} & \shortstack{\textbf{Tokens}\\\textbf{clean / corrupt}} & \shortstack{\textbf{Char. edit}\\\textbf{(\%)}} & \shortstack{\textbf{Token edit}\\\textbf{(\%)}} \\
\midrule
Top-down & 1{,}253.7 / 1{,}386.4 & 225.5 / 248.7 & 69.06 & 85.96 \\
Bottom-up & 1{,}703.5 / 1{,}528.4 & 307.6 / 275.7 & 68.92 & 86.63 \\
\bottomrule
\end{tabularx}
\end{table}

Table~\ref{tab:text_corruptions} summarizes these measurements. The results show substantial rewriting, beyond replacing only 10--20 tokens. The circuit errors include for instance confusing how common-source and common-gate circuits work, or swapping the reference and output roles in a current mirror.

\textbf{NetlistQA construction and scoring.}
NetlistQA (Netlist Question Answering) is programmatically derived from the verified explanation artifacts. It is a multiple-choice benchmark: each item contains a netlist, a question, a fixed list of answer options, and a stored gold answer. During evaluation, the model selects an option index, and correctness is determined by an exact match between the selected option and the stored gold answer; no LLM judge is used for NetlistQA scoring. NetlistQA uses a robustness-triplet protocol: a question is counted correct only if the model answers correctly for the original, scrambled, and anonymized versions of the same circuit. The scrambled and anonymized variants reduce any superficial cues: revealing node names such as \texttt{VIN}, \texttt{VOUT}, or \texttt{VDD} are replaced, and the component order is changed so that the model cannot rely on fixed line positions instead of on the connectivity. NetlistQA contains four task families that span both global and local reasoning: ClassQA asks for the overall topology identity, BlockQA asks for the functional sub-structures, RoleQA asks for the semantic role of a node, and PropQA asks about decisive local connectivity motifs. If $x_{\mathrm{orig}}$, $x_{\mathrm{scram}}$, and $x_{\mathrm{anon}}$ denote the three views of the same circuit-question pair, the reliable accuracy (RA) metric credits success only when all three are correct:
\begin{equation}
\mathrm{RA}(Q)=\mathbb{I}\!\left[
f(x_{\mathrm{orig}})=
f(x_{\mathrm{scram}})=
f(x_{\mathrm{anon}})=
\mathrm{correct}\right].
\label{eq:ra}
\end{equation}
Here, $\mathbb{I}[\cdot]$ is an indicator function: it equals 1 when the condition inside the brackets is true and 0 otherwise. This RA metric is stricter than ordinary accuracy, but it is better aligned with the circuit setting because success across all three views gives a stronger evidence that the model used connectivity rather than using revealing names or a fixed text order.

\section{Method}
\label{sec:method}
\begin{figure}[!t]
\centering
\includegraphics[width=\columnwidth]{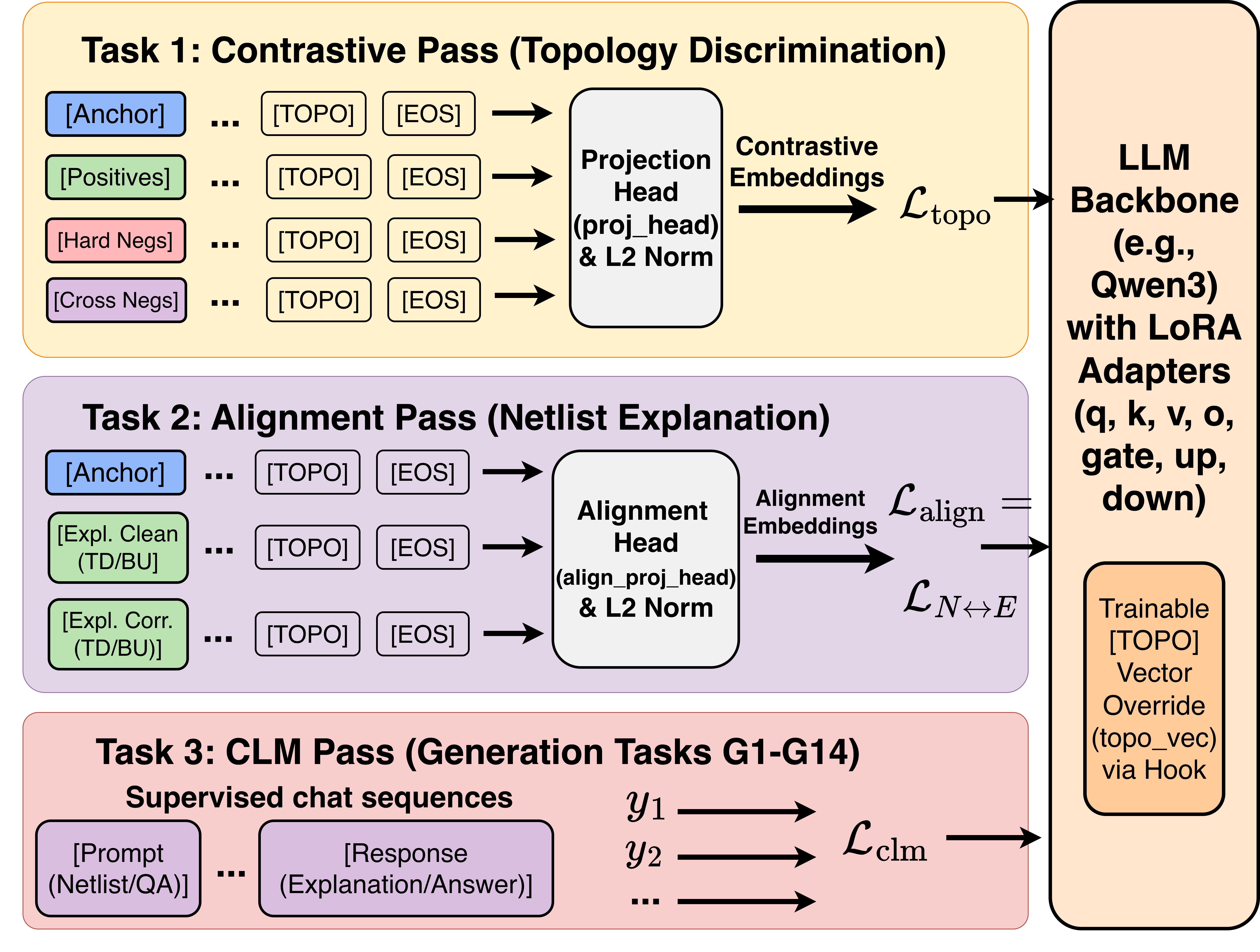}
\caption{AnaGlyph training overview: topology discrimination in the \topotok{} space (task 1), netlist--text alignment (task 2), and response-only language modeling (task 3) share one decoder-only backbone (right).}
\label{fig:trainover}
\end{figure}

\ana{} adapts a pretrained causal LLM while keeping native netlist text as the input format. The training objective has three connected parts: 1) topology discrimination, which teaches the model which netlist rewrites preserve or break circuit connectivity; 2) netlist--text alignment, which connects the learned circuit representation to design prompts and explanations; and 3) response training, which preserves the ability to answer questions and generate simulator-ready netlists. Fig.~\ref{fig:trainover} shows these three task types, and Algorithm~\ref{alg:training} summarizes the full training loop. We fine-tune the Qwen3-14B backbone \cite{qwen3} with Low-Rank Adaptation (LoRA) \cite{lora}, a parameter-efficient method that inserts small trainable low-rank adapter matrices into selected layers while keeping most pretrained weights fixed.

\subsection{Topology-Aware Architecture and Projections}
A causal LLM produces a hidden vector at every token position. These token-level vectors are needed for syntax-sensitive tasks such as completing a SPICE line or generating an explanation, but topology comparison needs one circuit-level summary. We therefore append a specialized \topotok{} token to every input sequence and use its final hidden vector as the summary of the complete netlist. We assign this token a unique learnable embedding vector $\mathbf{v}_{\texttt{topo}} \in \mathbb{R}^d$, optimized independently of the pretrained token embeddings. If $\mathbf{h}_\theta(x)$ denotes the final hidden vector at the \topotok{} position, two multilayer perceptron (MLP) projection heads map it into two task-specific spaces:
\begin{equation}
\mathbf{z}(x)=\frac{g_\phi(\mathbf{h}_\theta(x))}{\|g_\phi(\mathbf{h}_\theta(x))\|_2}, \qquad
\mathbf{a}(x)=\frac{k_\psi(\mathbf{h}_\theta(x))}{\|k_\psi(\mathbf{h}_\theta(x))\|_2}.
\end{equation}
Here, $g_\phi$ is the topology projection head used for topology/connectivity comparisons, and $k_\psi$ is the alignment projection head used for matching netlists with design text. The $\mathbf{z}$-space is optimized so that topology-preserving netlist variants are close and topology-breaking variants are far apart. The $\mathbf{a}$-space is optimized so that a netlist is close to the prompts, explanations, and derivations that describe the same circuit. Separating these two projections lets one backbone support both strict topology discrimination and language-facing EDA tasks.

In the mean-pooling ablation, we omit \topotok{} during both training and evaluation and average the final hidden vectors of all nonpadding tokens, including the end-of-sequence (EOS) token. Both projection heads are retained, and topology comparisons use the trained topology head.

\subsection{Contrastive Topology Discrimination}
The first training signal operates in the $\mathbf{z}$-space. For any anchor netlist $x$, topology-preserving variants $\mathcal{P}(x)$ should map close to $x$, while unrelated circuits and topology-breaking corruptions $\mathcal{U}(x)$ should map far from $x$. The topology-discrimination loss $\mathcal{L}_{\mathrm{topo}}$ used in Algorithm~\ref{alg:training} is:
\begin{equation}
\label{eq:contra}
\resizebox{0.98\columnwidth}{!}{$
\displaystyle
\begin{aligned}
\mathcal{L}_{\mathrm{topo}}=
-\frac{1}{|\mathcal{P}(x)|}
\sum_{x^+ \in \mathcal{P}(x)}
\log
\frac{\exp(\mathbf{z}^{\top}\mathbf{z}^{+}/\tau)}
{\exp(\mathbf{z}^{\top}\mathbf{z}^{+}/\tau)
+
\sum_{u \in \mathcal{U}(x)}
\exp\!\left((\mathbf{z}^{\top}\mathbf{z}_u +
m\,\delta_{\mathrm{hard}}(u))/\tau\right)} .
\end{aligned}
$}
\end{equation}
where $\mathbf{z}=\mathbf{z}(x)$, $\mathbf{z}^{+}=\mathbf{z}(x^+)$, and $\mathbf{z}_u=\mathbf{z}(u)$. The temperature $\tau$ parameter controls how sharply the loss penalizes close negatives; smaller values make the training more sensitive to small similarity differences. The scalar margin $m$ adds an extra penalty for hard negatives, and $\delta_{\mathrm{hard}}(u)$ is 1 only for topology-breaking corruptions. This loss $\mathcal{L}_{\mathrm{topo}}$ is applied during training to update the \topotok{} embedding, the LoRA adapters, and the topology projection head so that high-overlap netlists with decisive connectivity changes are not treated as harmless text variations.

\begin{algorithm}[!t]
\caption{AnaGlyph Training Procedure}
\label{alg:training}
\footnotesize
\begin{algorithmic}[1]
\STATE \textbf{Input:} pretrained LLM $f_\theta$, corpus $\mathcal{D}$, batch size $B$, and parameters $\tau$, $m$, $\lambda_1$, $\lambda_2$
\STATE \textbf{Initialize:} add \topotok{} with vector $\mathbf{v}_{\texttt{topo}}$; initialize LoRA parameters $\theta_{\mathrm{lora}}$ and heads $g_\phi$, $k_\psi$
\WHILE{not converged}
\STATE \textit{Data sampling and augmentation}
\STATE Sample batch $\mathcal{B}=\{x_i\}_{i=1}^{B}$
\FOR{each $x_i \in \mathcal{B}$}
\STATE Generate positives $\mathcal{P}(x_i)$ via renaming, shuffling, and formatting transforms
\STATE Generate hard negatives $\mathcal{N}_{\mathrm{hard}}(x_i)$ via shorts, opens, pin swaps, or mutations
\STATE Retrieve alignment positives $\mathcal{Y}^{+}_i$ and corrupted text negatives $\mathcal{Y}^{-}_i$
\STATE Form negative set $\mathcal{U}_i \leftarrow \mathcal{N}_{\mathrm{hard}}(x_i) \cup (\mathcal{B}\setminus\{x_i\})$
\ENDFOR
\STATE \textit{Forward pass and representation extraction}
\STATE Tokenize $\{x_i,\mathcal{P},\mathcal{U},\mathcal{Y}^{+},\mathcal{Y}^{-}\}$ and append \topotok{}
\STATE Compute hidden states $H \leftarrow f_\theta(\tilde{X})$
\STATE Pool $\mathbf{h} \leftarrow H_{\cdot,t_{\texttt{[TOPO]}}}$
\STATE \textit{Projection and loss computation}
\STATE $\mathbf{z} \leftarrow \mathrm{norm}(g_\phi(\mathbf{h}))$, \quad $\mathbf{a} \leftarrow \mathrm{norm}(k_\psi(\mathbf{h}))$
\STATE Compute $\mathcal{L}_{\mathrm{topo}}$ from Eq.~(\ref{eq:contra})
\STATE Compute $\mathcal{L}_{\mathrm{align}}$ from netlist--text pairs and corrupted explanations
\STATE Compute $\mathcal{L}_{\mathrm{clm}}$ on assistant response tokens
\STATE $\mathcal{L}_{\mathrm{total}} \leftarrow \mathcal{L}_{\mathrm{topo}} + \lambda_1 \mathcal{L}_{\mathrm{align}} + \lambda_2 \mathcal{L}_{\mathrm{clm}}$
\STATE Update $\mathbf{v}_{\texttt{topo}}$, $\theta_{\mathrm{lora}}$, $\phi$, and $\psi$ using $\nabla \mathcal{L}_{\mathrm{total}}$
\ENDWHILE
\end{algorithmic}
\end{algorithm}

\subsection{Cross-Modal Alignment and Generation}
Topology discrimination alone would produce a circuit embedding, but an LLM-based EDA tool must also connect that embedding to design tasks and explanation. The second training signal therefore aligns netlists with text in the $\mathbf{a}$-space. The goal is simple: the same netlist should be close to the prompt that asks for it, the explanation that describes it, and the derivation that justifies it, while being far from text for other circuits or corrupted explanations with plausible but wrong circuit reasoning. Denoting the positive text artifacts for a netlist $x$ as $\mathcal{Y}^+_x$, we use a symmetric retrieval objective over the netlist-to-text and text-to-netlist directions:
\begin{equation}
\label{eq:align}
\mathcal{L}_{\mathrm{align}}=
\frac{1}{|\mathcal{Y}^+_x|}\sum_{y \in \mathcal{Y}^+_x}
\frac{1}{2}\left(\mathcal{L}_{x \rightarrow y}+\mathcal{L}_{y \rightarrow x}\right).
\end{equation}
Here, $\mathcal{L}_{x \rightarrow y}$ and $\mathcal{L}_{y \rightarrow x}$ are contrastive retrieval losses: they increase the similarity for matched netlist--text pairs and decrease it for mismatched or corrupted pairs. This is what we mean by netlist--text alignment.

The third training signal is response-only causal-language-model training, following autoregressive LM and instruction-tuning practice \cite{gpt3,flan,instructgpt}. For a prompt $p$ and a desired response $y$, the prompt is used only as conditioning context; the loss is applied only to the response tokens that the model should learn to produce. This preserves prompt-driven controllability for tasks like question answering, netlist correction, circuit explanation, and simulation-ready netlist generation:
\begin{equation}
\label{eq:clm}
\mathcal{L}_{\mathrm{clm}}=
-\mathbb{E}_{(p,y)}
\Big[\sum_{t=1}^{|y|}
\log P_\theta(y_t \mid p, y_{<t})\Big].
\end{equation}
where $\mathbb{E}_{(p,y)}$ is the expectation over prompt--response pairs, and $P_\theta$ is the model probability assigned by parameters $\theta$ to the next response token.
The total \ana{} training objective minimized in Algorithm~\ref{alg:training} is
\begin{equation}
\label{eq:total}
\mathcal{L}=\mathcal{L}_{\mathrm{topo}}+\lambda_1 \mathcal{L}_{\mathrm{align}}+\lambda_2 \mathcal{L}_{\mathrm{clm}}.
\end{equation}
In practice, each batch contains topology-preserving positives, topology-breaking hard negatives, cross-circuit negatives, clean explanation artifacts, corrupted explanation artifacts, and prompt--response examples. All three losses backpropagate through the same decoder, but only the LoRA adapters, the \topotok{} embedding, and the two projection heads are updated. This keeps the adaptation lightweight while preserving one unified model for topology discrimination, retrieval, question answering, and circuit netlist or circuit explanation generation.

The use of a dedicated \topotok{} token is also a practical design choice. The topology loss acts mainly through one circuit-level summary vector, so it can learn invariance to harmless naming and formatting changes without forcing every token-level state to ignore syntax. The ordinary token states remain available for tasks where exact sequence information matters, such as preserving pin order, writing valid SPICE syntax, and generating explanations.

\section{Experiments}
\label{sec:experiments}
\begin{figure*}[!t]
\centering
\begin{minipage}[t]{0.31\textwidth}
\centering
\includegraphics[width=\linewidth]{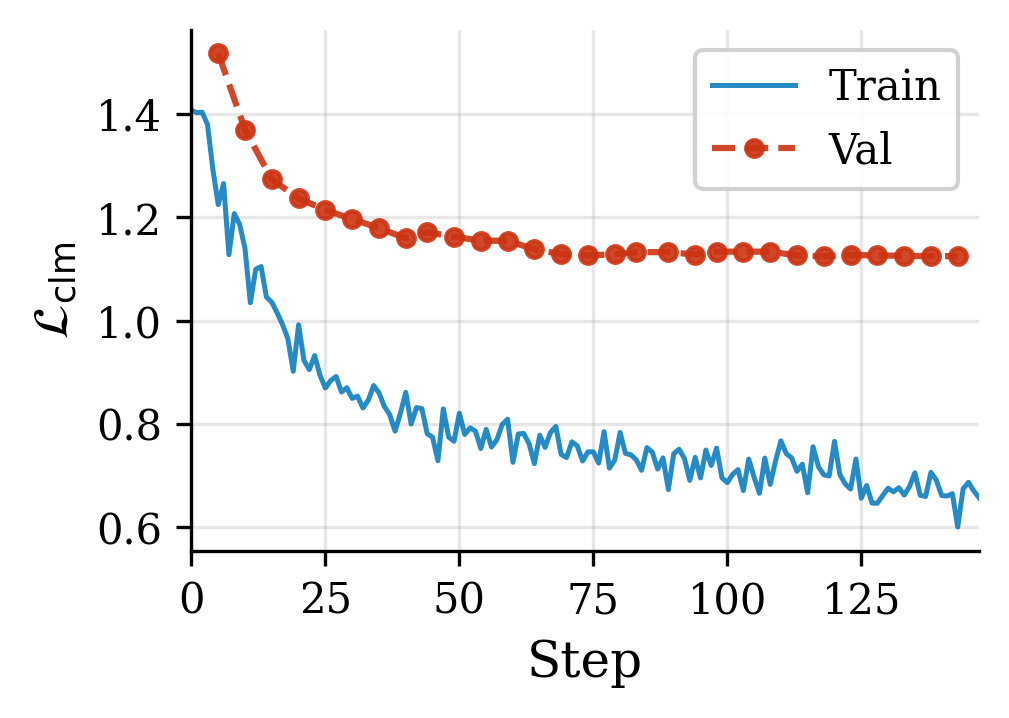}\\[-0.2em]
\footnotesize (a) Response-only CLM loss
\end{minipage}\hfill
\begin{minipage}[t]{0.31\textwidth}
\centering
\includegraphics[width=\linewidth]{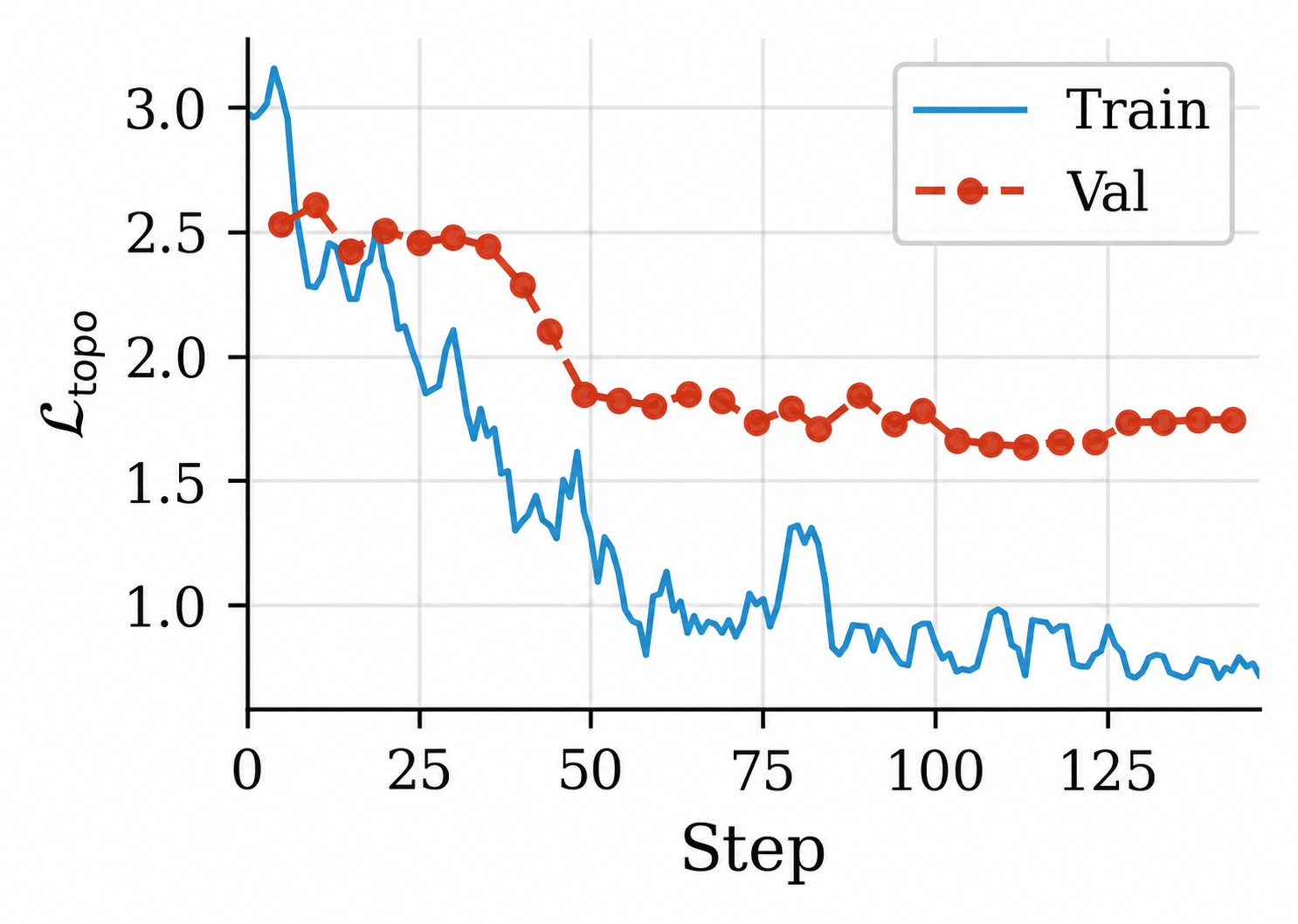}\\[-0.2em]
\footnotesize (b) Topology contrastive loss
\end{minipage}\hfill
\begin{minipage}[t]{0.31\textwidth}
\centering
\includegraphics[width=\linewidth]{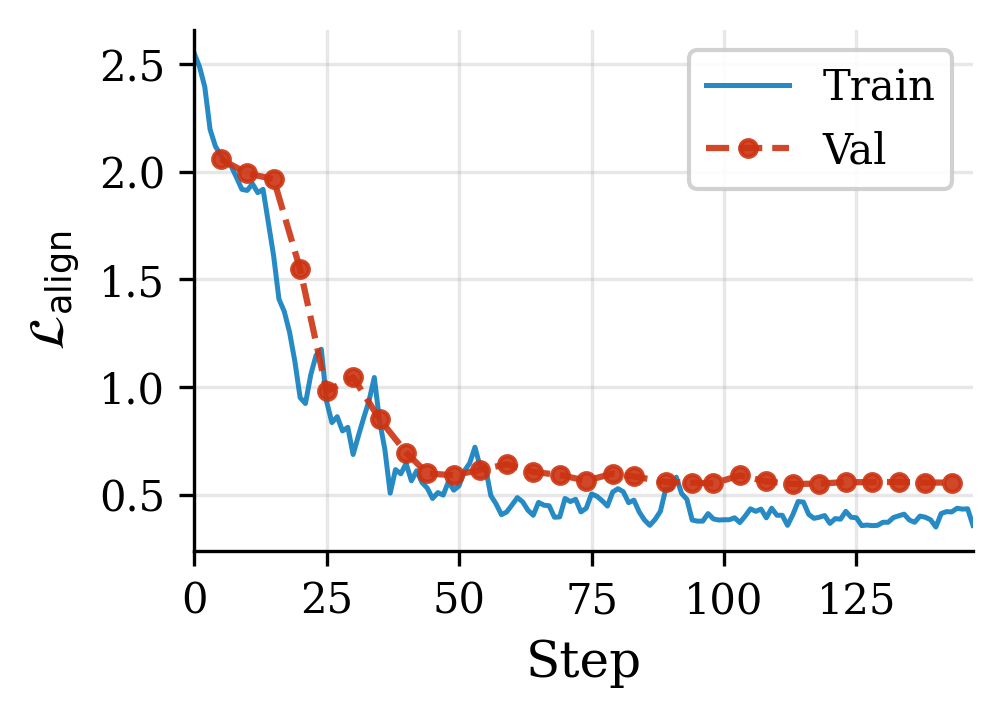}\\[-0.2em]
\footnotesize (c) Netlist-text alignment loss
\end{minipage}
\caption{Training dynamics of the AnaGlyph objectives. The response-only CLM loss, topology contrastive loss, and netlist-text alignment loss converge stably, indicating that topology-aware representation learning can be combined with prompt-response fine-tuning in one model.}
\label{fig:training_dynamics}
\end{figure*}

\begin{figure*}[!t]
\centering
\begin{minipage}[t]{0.31\textwidth}
\centering
\includegraphics[width=\linewidth]{figures/training_loss_contra.png}\\[-0.2em]
\footnotesize (a) Full model with hard negatives
\end{minipage}\hspace{0.08\textwidth}
\begin{minipage}[t]{0.31\textwidth}
\centering
\includegraphics[width=\linewidth]{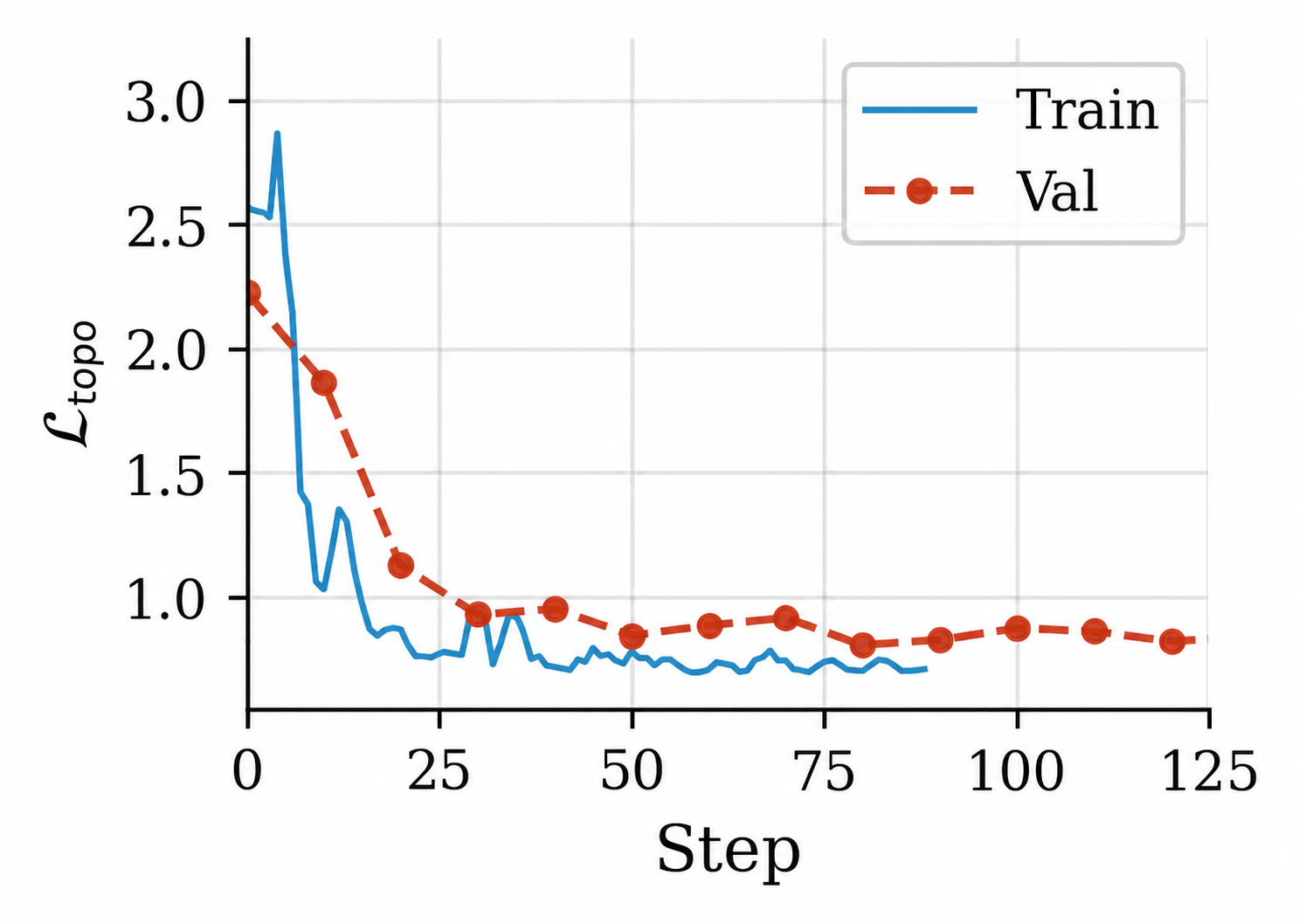}\\[-0.2em]
\footnotesize (b) No hard negatives
\end{minipage}
\caption{Contrastive dynamics with and without hard negatives. The no-hard-negative model (right) converges quickly because unrelated circuits can often be separated by names, formatting, device counts, or line-order patterns; the full model with hard negatives (left) remains harder because textually similar topology-breaking negatives force connectivity-sensitive discrimination.}
\label{fig:hardneg_dynamics}
\end{figure*}

\subsection{Experimental Setup}
Training uses Qwen3-14B~\cite{qwen3} on two NVIDIA H100 GPUs. The contrastive netlist encoder used a 512-token context, while generative training and evaluation used up to 2048 tokens. This split follows the intended use: topology learning is trained on moderate-length native netlists, while question answering and generation (of circuit netlist or circuit explanation) need longer working context. The training stack has used one shared backbone with a topology head, an alignment head, and a response-only Causal Language Modeling (CLM) objective so that the model used for topology comparison is also the model used for retrieval, explanation, question answering, and generation.

The baselines cover language-native and structure-aware representations. Language-native baselines include the unadapted Qwen3-14B backbone and commercial embeddings from OpenAI and Google. Structure-aware baselines include AnalogGenie \cite{analoggenie} for sequence-oriented topology modeling and GIN \cite{gin} for graph-only topology discrimination. For GIN, each netlist is parsed into a circuit graph, and the graph encoder is trained on the same positive pairs and topology-breaking hard negatives used for \ana{}.

For the component comparisons, we train the Qwen3-14B variants with LoRA rank 32 and alpha 64. They use the same training/test split and training budget, with the same amount of response training. Each ablation changes only the component being tested. Base and SFT use mean pooling over content tokens, without adding an untrained projection head. Models with trained topology or alignment heads use those heads. Among the negative test pairs, 80\% are local corruptions and 20\% are pairs from different circuits. Equivalent pairs are labeled positive, and a higher similarity indicates equivalence.

We choose classification thresholds using only training examples and keep them fixed during testing. We also report AUROC, which measures how well the model separates equivalent and nonequivalent pairs across thresholds. We check and normalize embeddings in float32 before computing similarities.

For generation, all Qwen3-14B variants use the same prompts, ten samples per prompt, sampling settings, and verification checks. All NetlistQA models receive the same questions and answer options and use the same scoring rules. Commercial models are evaluated zero-shot, without external retrieval or repeated debugging attempts.

\begin{table}[!t]
\caption{Main \ana{} training hyperparameters.}
\label{tab:hyperparams}
\centering
\scriptsize
\setlength{\tabcolsep}{2.8pt}
\begin{tabular*}{\columnwidth}{@{\extracolsep{\fill}}>{\raggedright\arraybackslash}p{3.15cm}>{\raggedright\arraybackslash}p{4.35cm}@{}}
\toprule
\textbf{Setting} & \textbf{Value} \\
\midrule
\multicolumn{2}{c}{\textit{Model and Optimization}} \\
\midrule
Base model & Qwen3-14B \\
Precision & bfloat16 \\
Optimizer & AdamW (8-bit) \\
Effective batch size & 32 \\
Learning rate & $2 \times 10^{-4}$ \\
LR schedule & Cosine \\
Warmup steps & 30 \\
Weight decay & 0.01 \\
Generative context & 2048 \\
Contrastive context & 512 \\
Hardware & 2$\times$H100 \\
\midrule
\multicolumn{2}{c}{\textit{LoRA Adapter Configuration}} \\
\midrule
LoRA rank / alpha & 32 / 64 \\
LoRA dropout & 0.05 \\
Target modules & $q,k,v,o,$ gate, up, down \\
\midrule
\multicolumn{2}{c}{\textit{Topology Contrastive Objective}} \\
\midrule
Temperature $\tau$ & 0.07 \\
Hard-negative margin $m$ & 0.05 \\
Positives per anchor & 2 \\
Hard negatives per anchor & 6 \\
Cross-circuit negatives & 4 \\
Hard-ratio curriculum & $0.0 \rightarrow 0.7$ over 100 steps \\
Projection head & MLP Hidden$\rightarrow$Hidden$\rightarrow$256 \\
\midrule
\multicolumn{2}{c}{\textit{Alignment and CLM}} \\
\midrule
Alignment weight / temp. & 1.0 / 0.07 \\
CLM weight & $0.3 \rightarrow 0.5 \rightarrow 0.8$ \\
Ablation variants & Same Qwen3-14B model/data; remove one component \\
\bottomrule
\end{tabular*}
\end{table}

NetlistQA uses the reliable accuracy (RA) criterion in Eq.~(\ref{eq:ra}). Generation uses pass@1 and pass@5, that will be defined in Section~\ref{sec:generation}.

Table~\ref{tab:hyperparams} collects the settings of the main optimization, LoRA, and the multi-objective hyperparameters used for \ana{} and its ablated variants.

\subsection{Training Dynamics}
Fig.~\ref{fig:training_dynamics} shows that the three-objective training remains stable over time. The CLM curve continues to decrease while the topology and alignment objectives converge, which indicates that topology-aware representation learning does not prevent the model from learning prompt-response behavior. This matters because \ana{} is intended as one local LLM for the full netlist workflow: topology comparison, retrieval from design intent, question answering, explanation, and simulation-ready netlist generation.

The hard-negative comparison in Fig.~\ref{fig:hardneg_dynamics} is especially important. Without topology-breaking negatives, the topology contrastive loss drops quickly because unrelated circuits can often be separated by text patterns such as node names, instance names, line order, device count, or subcircuit names. With hard negatives, the optimization is harder because the corrupted netlists intentionally preserve much of the same text while changing a decisive connection. Slower contrastive convergence is therefore expected: the model cannot solve the task only from text patterns without checking connectivity.

\begin{table}[!t]
\caption{Topology-equivalence classification. \ana{} performs the task directly from native netlist text with an LLM interface; GIN is a graph encoder trained on the same positive and negative circuit pairs after parsing netlists into explicit graphs. Classification thresholds are chosen on training examples and fixed during testing.}
\label{tab:topoeq}
\centering
\scriptsize
\setlength{\tabcolsep}{3.6pt}
\begin{tabular*}{\columnwidth}{@{\extracolsep{\fill}}lccccc@{}}
\toprule
\textbf{Method} & \textbf{Acc.} & \textbf{Prec.} & \textbf{Rec.} & \textbf{F1} & \textbf{AUROC} \\
\midrule
Base Qwen3-14B   & 13.5 & 4.2 & 12.6 & 6.3 & 9.6 \\
OpenAI embedding & 26.8 & 8.3 & 31.2 & 13.1 & 23.4 \\
Google embedding & 25.8 & 16.1 & 75.9 & 26.5 & 25.5 \\
AnalogGenie      & 20.0 & 20.0 & \textbf{100.0} & 33.2 & 38.6 \\
GIN (graph)      & \textbf{86.7} & \textbf{99.8} & 51.4 & \textbf{67.9} & \textbf{95.5} \\
\textbf{AnaGlyph} & \textbf{74.2} & \textbf{47.1} & \textbf{94.9} & \textbf{62.9} & \textbf{85.6} \\
\quad Mean pooling & 71.6 & 44.5 & 93.3 & 60.3 & 83.5 \\
\quad w/o hard neg. & 40.0 & 27.6 & 98.5 & 43.1 & 32.7 \\
\bottomrule
\end{tabular*}
\end{table}

\subsection{Topology-Equivalence Classification}
Table~\ref{tab:topoeq} evaluates whether a model can identify equivalent connectivity under benign syntax changes while rejecting topology-breaking edits. GIN~\cite{gin} is a strong structural reference for this task because it receives an explicit circuit graph. \ana{} performs the comparison directly from native netlist text while retaining the language-model interface used for retrieval, explanation, question answering, and generation. Its topology $F_1$ is 62.9\%, compared with 6.3\% for the base model and 10.8\% for response-only SFT.

Hard-negative supervision provides the dominant contribution to topology discrimination, exceeding the influence of the pooling architecture. Removing hard negatives reduces the topology $F_1$ from 62.9\% to 43.1\%, whereas switching from dedicated-token readout to mean pooling yields 60.3\%. Conversely, removing text alignment preserves the topology $F_1$ at 62.5\% but drops the intent-retrieval R@1 from 35.8\% to 8.6\%. The objectives target distinct capabilities: hard-negative contrastive losses govern terminal-level connectivity discrimination, whereas cross-modal alignment supports natural language intent retrieval.

The base model's low AUROC (9.6\%) reflects how it ranks the test pairs: local corruptions receive higher similarity scores than equivalent rewrites. The average cosine similarity to the original netlist is 0.9999 for local corruptions, 0.9753 for equivalent rewrites, and 0.9721 for unrelated circuits. When equivalent pairs are compared with local corruptions, AUROC is nearly zero; against unrelated circuits, it is 47.9\%. With the 80/20 test mixture, the weighted average of the two AUROC values is approximately 9.6\%.

Local corruptions change few tokens, while equivalent rewrites can replace many node and device names. This pattern indicates that the base model relies strongly on text similarity when comparing circuits.

\begin{table}[!t]
\caption{Topology-aware retrieval. Task A is netlist-to-netlist search, where the input is a query netlist; Task B is text-to-netlist intent search, where the input is a natural-language design query and the output is a ranked list of candidate netlists.}
\label{tab:retrieval}
\centering
\scriptsize
\setlength{\tabcolsep}{2.6pt}
\begin{tabular*}{\columnwidth}{@{\extracolsep{\fill}}lccc|ccc@{}}
\toprule
& \multicolumn{3}{c|}{\textbf{Task A}} & \multicolumn{3}{c}{\textbf{Task B}} \\
\textbf{Method} & \textbf{R@1} & \textbf{R@5} & \textbf{MRR} & \textbf{R@1} & \textbf{R@5} & \textbf{MRR} \\
\midrule
OpenAI embedding & 84.2 & 96.6 & 0.89 & 7.9 & 29.8 & 0.15 \\
Google embedding & 53.4 & 86.9 & 0.67 & 27.8 & 60.3 & 0.40 \\
AnalogGenie      & 29.3 & 52.6 & 0.40 & -- & -- & -- \\
GIN (graph)      & 53.9 & 86.4 & 0.68 & -- & -- & -- \\
\textbf{AnaGlyph} & \textbf{85.6} & \textbf{98.2} & \textbf{0.91} & \textbf{35.8} & \textbf{67.6} & \textbf{0.47} \\
\bottomrule
\end{tabular*}
\end{table}

\subsection{Topology-Aware Retrieval}
Table~\ref{tab:retrieval} separates two use cases. In Task A, the input is a netlist and the system retrieves other netlists with a matching or related circuit structure. In Task B, the input is a natural-language design request: the prompt asks for a circuit or netlist satisfying a functional intent, not for a supplied structure to be matched. It states the desired circuit behavior and coarse design cues, such as a folded-cascode OTA with common-mode feedback, a dynamic comparator with a cross-coupled regenerative core, or a load/bias style, and the system retrieves the netlist that best matches that requested intent. This is why we call Task B intent search: it evaluates whether a designer-facing text query can be mapped to the correct circuit topology. \ana{} improves such text-to-netlist retrieval because the alignment objective trains the same topology summary to be close to the prompts and explanations associated with the corresponding circuit.

Graph encoders remain useful for structural search after a netlist has been parsed into a graph, and Table~\ref{tab:retrieval} includes GIN as this structural reference point. Task B evaluates a different interface: whether the same local decoder can map designer-facing language into the aligned topology space while also supporting netlist-native retrieval. The results show that \ana{} provides both interfaces through one text-native model.

In Task A of Table~\ref{tab:retrieval}, \ana{} achieves 85.6\% netlist-to-netlist retrieval R@1, compared with 29.3\% for AnalogGenie, an improvement of 56.3 percentage points. AnalogGenie was developed for circuit topology generation; here, we evaluate its learned representations for structural retrieval.

\subsection{NetlistQA}
NetlistQA contains 528 questions from 132 held-out test circuits. A question counts as correct only if the model answers it correctly for all three netlist versions: original, scrambled, and anonymized. Reliable accuracy (RA) is the percentage of questions that meet this requirement. This tests robustness to netlist line ordering and node renaming. Missing or invalid answers count as incorrect. All models receive the same questions, answer options, and required output format, using zero-shot prompting and greedy decoding.

\begin{table}[!htbp]
\caption{NetlistQA reliable accuracy (RA). A question counts as correct only when all three netlist views are answered correctly. All systems use the same 528 questions and zero-shot, greedy decoding.}
\label{tab:netlistqa}
\centering
\footnotesize
\setlength{\tabcolsep}{2pt}
\renewcommand{\arraystretch}{1.12}
\begin{tabularx}{\columnwidth}{@{}lYcc@{}}
\toprule
\textbf{System} & \textbf{Model configuration} & \shortstack{\textbf{Correct}\\\textbf{/ 528}} & \shortstack{\textbf{RA}\\\textbf{(\%)}} \\
\midrule
Base & Qwen3-14B & 255 & 48.3 \\
SFT-only & Qwen3-14B, response-only adapter & 348 & 65.9 \\
\textbf{\ana{}} & \textbf{Qwen3-14B, full multi-task adapter} & \textbf{442} & \textbf{83.7} \\
GPT Baseline & \texttt{gpt-5.2}, zero-shot & 477 & 90.3 \\
Gemini Baseline & \texttt{gemini-3-pro-preview}, zero-shot & 496 & 93.9 \\
\bottomrule
\end{tabularx}
\end{table}

Table~\ref{tab:netlistqa} reports the results. \ana{} improves reliable accuracy from 65.9\% for SFT to 83.7\%, a gain of 17.8 percentage points on the same Qwen3-14B backbone. GPT-5.2 and Gemini 3 Pro Preview serve as commercial baselines. Gemini also generated and filtered these questions, which may favor its benchmark score. We also report a separate evaluation on 48 independently written questions in Section~\ref{sec:challenge} and Table~\ref{tab:independent_qa}.

\subsection{Netlist Generation}
\label{sec:generation}
We evaluate netlist generation across sixteen benchmark categories. All sixteen circuit families are represented in \ana{}'s training data. For \ana{} and the Qwen3-14B component variants, we generate ten completions per prompt and compute:

\begin{equation}
\mathrm{pass@}k = 1 - \frac{\binom{10-c}{k}}{\binom{10}{k}}.
\label{eq:passk}
\end{equation}

Here, $c$ is the number of completions that pass the verification out of the ten generated samples. The scores are averaged within each category and then across the sixteen categories. A completion passes only if it runs in ngspice, passes the topology checks, and matches the requested circuit class.

Verification uses ngspice with standardized device models. Gemini 3 Pro Preview (\texttt{gemini-3-pro-preview}) checks the circuit class. The topology-integrity rules detect general connectivity problems such as floating nodes, shorted supplies, self-shorted devices, missing bias paths, and other fatal structural violations.

\begin{table}[!t]
\caption{Netlist generation on MASALA-CHAI \cite{masala} circuit categories. Entries report pass@1/pass@5 (\%). SFT-only and \ana{} use the same Qwen3-14B backbone and evaluation protocol, with ten samples per prompt and the standard unbiased estimator. The DeepSeek-34B+FT results are quoted from MASALA-CHAI and were not reevaluated with our verifier.}
\label{tab:generation}
\centering
\scriptsize
\setlength{\tabcolsep}{2pt}
\renewcommand{\arraystretch}{1.12}
\begin{tabularx}{\columnwidth}{@{}cYccc@{}}
\toprule
\textbf{ID} & \textbf{Circuit family} & \shortstack{\textbf{DeepSeek-}\\\textbf{34B+FT}} & \shortstack{\textbf{Qwen3-14B}\\\textbf{SFT-only}} & \textbf{AnaGlyph} \\
\midrule
1 & Common-source amplifier & 40.0/95.8 & 70.0/100.0 & \textbf{90.0/100.0} \\
2 & Two-stage resistive common source & 26.7/84.6 & 60.0/100.0 & \textbf{70.0/100.0} \\
3 & Common drain / common gate & 40.0/94.9 & 45.0/95.8 & \textbf{55.0/98.8} \\
4 & RC low-pass filter & 26.7/84.6 & 80.0/100.0 & \textbf{90.0/100.0} \\
5 & Source-degenerated amplifier & 13.3/57.1 & 50.0/99.6 & \textbf{70.0/100.0} \\
6 & Current mirror & 26.7/84.6 & 70.0/100.0 & \textbf{90.0/100.0} \\
7 & Common source with active load & 6.7/33.3 & 50.0/99.6 & \textbf{80.0/100.0} \\
8 & Resistively loaded NMOS cascode & 0.0/0.0 & 50.0/99.6 & \textbf{80.0/100.0} \\
9 & Differential amplifier & 0.0/0.0 & 40.0/97.6 & \textbf{60.0/100.0} \\
10 & Diode-connected load amplifier & 0.0/0.0 & 20.0/77.8 & \textbf{40.0/97.6} \\
11 & MOS buffer & 0.0/0.0 & 40.0/97.6 & \textbf{50.0/99.6} \\
12 & Miller-compensated two-stage op-amp & 0.0/0.0 & 10.0/50.0 & \textbf{20.0/77.8} \\
13 & Two-stage differential-input / single-output op-amp & 0.0/0.0 & 10.0/50.0 & \textbf{20.0/77.8} \\
14 & Cross-coupled LC oscillator & 0.0/0.0 & 30.0/91.7 & \textbf{60.0/100.0} \\
15 & Telescopic cascode op-amp & 0.0/0.0 & 10.0/50.0 & \textbf{20.0/77.8} \\
16 & Bandgap reference & 0.0/0.0 & 10.0/50.0 & \textbf{30.0/91.7} \\
\midrule
\multicolumn{2}{l}{\textbf{Average}} & 11.3/33.4 & \textbf{40.3/85.0} & \textbf{57.8/95.1} \\
\bottomrule
\end{tabularx}
\end{table}

Table~\ref{tab:generation} compares the response-only SFT and full \ana{} on Qwen3-14B, alongside DeepSeek-34B+FT. SFT achieves 40.3\% pass@1 and 85.0\% pass@5, while \ana{} reaches 57.8\% and 95.1\%, respectively. Under matched prompts, sampling settings, and verification, adding the topology and text-alignment supervision improves generation by 17.5 percentage points at pass@1 and 10.1 points at pass@5.

DeepSeek-34B+FT scores 11.3\% pass@1 and 33.4\% pass@5. Table~\ref{tab:ablation} extends the comparison to the Qwen3-14B base model and all its component variants under the same generation protocol.

\subsection{Legal Functional Changes and Independent QA}
\label{sec:challenge}
We selected 24 circuits from the test set to evaluate whether the model can distinguish valid circuits with different electrical behavior. For each circuit, we compared a rewrite that preserves its connections with a valid version that changes its behavior. We tested three types of change: adding or removing cascode devices, replacing diode-connected loads with separately biased current-source loads, and moving Miller-compensation connections (eight cases per type). We checked the DC operating points and AC responses to verify valid operation and a change in behavior. We count a case as correct when the rewrite has a higher embedding similarity to the original circuit than the modified version does. Ties count as incorrect.

\begin{table}[!htbp]
\caption{Ranking valid circuit variants. Each of the 24 test circuits is paired with a connectivity-preserving rewrite and a valid functional change. Ties count as incorrect.}
\label{tab:functional_changes}
\centering
\footnotesize
\setlength{\tabcolsep}{2pt}
\renewcommand{\arraystretch}{1.12}
\begin{tabularx}{\columnwidth}{@{}Yccccc@{}}
\toprule
\textbf{Model} & \shortstack{\textbf{Cascode}\\\textbf{/ 8}} & \shortstack{\textbf{Biased load}\\\textbf{/ 8}} & \shortstack{\textbf{Miller node}\\\textbf{/ 8}} & \shortstack{\textbf{Total}\\\textbf{/ 24}} & \shortstack{\textbf{Acc.}\\\textbf{(\%)}} \\
\midrule
Base & 3 & 4 & 4 & 11 & 45.8 \\
SFT-only & 5 & 5 & 5 & 15 & 62.5 \\
Without hard negatives & 5 & 6 & 6 & 17 & 70.8 \\
\textbf{Full \ana{}} & \textbf{7} & \textbf{7} & \textbf{7} & \textbf{21} & \textbf{87.5} \\
\bottomrule
\end{tabularx}
\end{table}

Table~\ref{tab:functional_changes} reports the rankings. \ana{} correctly ranks 21 of the 24 cases (87.5\%), compared with 62.5\% for SFT-only and 70.8\% for the model trained without hard negatives. Adding hard negatives improves the ranking accuracy by 16.7 percentage points, supporting their use for distinguishing valid circuits with different electrical behavior.

We also wrote 48 multiple-choice questions directly from these netlists, independently of the automated explanation pipeline. There are two questions per circuit and 12 in each of the four QA categories: ClassQA, BlockQA, RoleQA, and PropQA. As in NetlistQA, a question counts as correct only if it is answered correctly for all three netlist versions: original, scrambled, and anonymized. Missing or invalid answers count as incorrect.

\begin{table}[!htbp]
\caption{Reliable accuracy on 48 independently authored questions. Each question must be answered correctly for the original, scrambled, and anonymized netlist.}
\label{tab:independent_qa}
\centering
\footnotesize
\setlength{\tabcolsep}{2pt}
\renewcommand{\arraystretch}{1.12}
\begin{tabularx}{\columnwidth}{@{}Ycccccc@{}}
\toprule
\textbf{Model} & \shortstack{\textbf{ClassQA}\\\textbf{/ 12}} & \shortstack{\textbf{BlockQA}\\\textbf{/ 12}} & \shortstack{\textbf{RoleQA}\\\textbf{/ 12}} & \shortstack{\textbf{PropQA}\\\textbf{/ 12}} & \shortstack{\textbf{Total}\\\textbf{/ 48}} & \shortstack{\textbf{RA}\\\textbf{(\%)}} \\
\midrule
Base & 7 & 5 & 6 & 7 & 25 & 52.1 \\
SFT-only & 9 & 7 & 7 & 8 & 31 & 64.6 \\
\textbf{Full \ana{}} & \textbf{10} & \textbf{9} & \textbf{9} & \textbf{10} & \textbf{38} & \textbf{79.2} \\
\bottomrule
\end{tabularx}
\end{table}

Table~\ref{tab:independent_qa} shows that \ana{} achieves 79.2\% reliable accuracy, compared with 64.6\% for SFT-only, a gain of 14.6 percentage points. This shows that its advantage also holds on manually written questions created independently of the automated explanation pipeline.

\subsection{Structural Probes}
\begin{figure*}[!t]
\centering
\includegraphics[width=\textwidth]{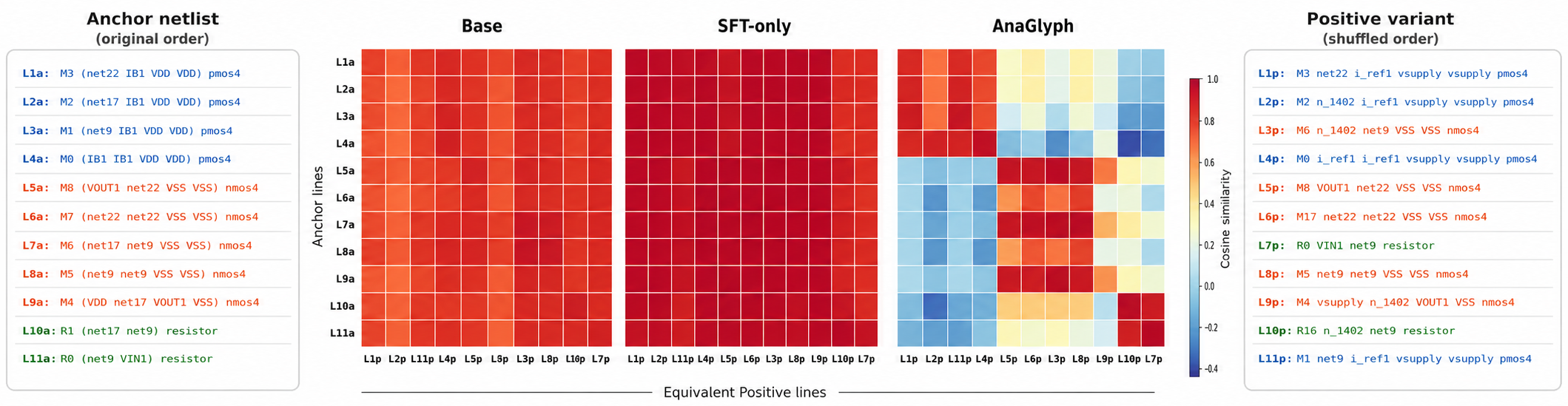}
\caption{Leave-one-line-out structural probe on an anchor netlist (left) and a topology-preserving rewritten netlist of the same circuit (right). In each heatmap, rows correspond to component lines in the anchor netlist, columns correspond to component lines in the rewritten netlist, and the color indicates cosine similarity between leave-one-line-out effects on the full-netlist topology embedding. AnaGlyph shows a much better equivalency of similar lines (diagonal) and non-similarity of different lines (off-diagonal), which means that the model identifies the same circuit elements and blocks across renaming and line shuffling much better than simple supervised fine-tuning.}
\label{fig:structural_probe}
\end{figure*}

The task-level metrics are complemented by two direct structural probes on one representative circuit and a topology-preserving rewritten copy of the same netlist. The rewritten copy is a positive view: node names and line order are changed, but the circuit connectivity is unchanged. First, we use a line-pair representation probe. For each component line, we compare the representation of the line in the original netlist with the corresponding line in the rewritten netlist. Matched pairs are the same circuit element across the two views; mismatched pairs are different elements. Quantitatively, we summarize this first probe by its matched-versus-mismatched similarity gap: 0.605 for \ana{}, compared with 0.025 for the base model and 0.029 for SFT-only, where the SFT-only denotes supervised fine-tuning on prompt--response examples without the topology contrastive and alignment objectives.

Second, we have also run a leave-one-line-out probe on the full-netlist \topotok{} embedding. For each line, the line is removed, the netlist is re-encoded, and the change in the full-netlist topology embedding is measured. If the model has learned component-level circuit structure, removing the same circuit element from the original and rewritten netlists should produce similar embedding changes. This second probe gives a matched-versus-mismatched gap of 0.466 for \ana{}, versus 0.039 and 0.092 for the base and SFT-only models.

Fig.~\ref{fig:structural_probe} visualizes the second, leave-one-line-out probe; the scalar gaps for both probes are reported above.
On this example, \ana{} distinguishes matching from non-matching component lines more clearly than the base and SFT-only models, even after node renaming and line shuffling. Both probes support AnaGlyph's ability to capture circuit structure across these changes.

\subsection{Controlled Same-Backbone Ablation}
\label{sec:ablation}
\begin{table}[!htbp]
\caption{Matched Qwen3-14B component ablation (all scores in \%). Adapted models use LoRA rank 32 / alpha 64, the same split and training budget, and matched response training. Generation uses identical prompts, ten samples per prompt, sampling settings, and verification.}
\label{tab:ablation}
\centering
\footnotesize
\setlength{\tabcolsep}{2pt}
\renewcommand{\arraystretch}{1.12}
\begin{tabularx}{\columnwidth}{@{}Yccccc@{}}
\toprule
\textbf{Model} & \shortstack{\textbf{Topo.}\\\textbf{$F_1$}} & \shortstack{\textbf{Intent}\\\textbf{R@1}} & \shortstack{\textbf{NetlistQA}\\\textbf{RA}} & \shortstack{\textbf{Gen.}\\\textbf{pass@1}} & \shortstack{\textbf{Gen.}\\\textbf{pass@5}} \\
\midrule
Base Qwen3-14B & 6.3 & 5.2 & 48.3 & 10.6 & 24.8 \\
SFT-only & 10.8 & 12.4 & 65.9 & 40.3 & 85.0 \\
Without hard negatives & 43.1 & 28.6 & 69.5 & 46.3 & 88.3 \\
Mean pooling & 60.3 & 30.4 & 79.2 & 55.6 & 94.7 \\
Without alignment & 62.5 & 8.6 & 71.3 & 50.0 & 91.9 \\
\textbf{Full \ana{}} & \textbf{62.9} & \textbf{35.8} & \textbf{83.7} & \textbf{57.8} & \textbf{95.1} \\
\bottomrule
\end{tabularx}
\end{table}

Table~\ref{tab:ablation} compares the full model with the base model, response-only SFT, and component variants. Removing hard negatives lowers the topology $F_1$ from 62.9\% to 43.1\%, showing their importance for distinguishing circuit connectivity. Removing text alignment lowers the intent retrieval R@1 from 35.8\% to 8.6\%, while the topology $F_1$ changes little (62.9\% to 62.5\%). This shows that alignment mainly helps to connect circuit representations with natural-language queries.

Supervised fine-tuning improves the generation pass@1 from 10.6\% to 40.3\%, and full \ana{} increases it to 57.8\%. Compared with SFT-only, \ana{} improves the topology $F_1$ by 52.1 percentage points, the NetlistQA reliable accuracy by 17.8 points, and the generation pass@1 by 17.5 points.

Using \topotok{} improves the topology $F_1$ from 60.3\% to 62.9\% (+2.6 percentage points) and the generation pass@1 from 55.6\% to 57.8\% (+2.2 points) compared with mean pooling. Their pass@5 results are close: 95.1\% for \topotok{} and 94.7\% for mean pooling. The \topotok{} readout outperforms mean pooling on all metrics in Table~\ref{tab:ablation}, supporting its use as \ana{}'s circuit-level representation.

Together, these results show that topology contrastive learning and text alignment improve the topology classification, retrieval, question answering, and generation beyond response-only fine-tuning.

Our experiments use Qwen3-14B, and the generation benchmark covers a wide variety of sixteen analog circuit families represented in the training data. Our generation checks cover the ngspice execution, the circuit topology, and the circuit class, but they do not provide a full verification against detailed analog performance requirements.

\section{Conclusion}
This paper presented \ana{}, a framework that teaches a pretrained language model to recognize circuit connectivity directly from native SPICE netlists. It combines contrastive training on circuit variants with netlist--text alignment and response-only fine-tuning, allowing one model to compare circuits, retrieve designs, answer questions, and generate netlists. Compared with SFT-only using the same Qwen3-14B backbone and training data, \ana{} improves the ranking accuracy on valid circuit variants by 25.0 percentage points, the intent retrieval R@1 by 23.4 points, the NetlistQA reliable accuracy by 17.8 points, and the generation pass@1 by 17.5 points. These results show that topology-aware training provides a practical foundation for using language models in analog design automation.

\section*{Acknowledgment}
This work has been funded by the ERC Advanced Grant AnalogCreate (n$^{\circ}$ 101019982).

\noindent OpenAI ChatGPT and Google Gemini were used for language polishing in portions of the Abstract, Introduction, Method, Experiments, and Conclusion. The authors reviewed and edited all outputs and take full responsibility for the content.

\bibliographystyle{IEEEtran}
\bibliography{references}

\begin{IEEEbiography}[{\includegraphics[width=1in,height=1.25in,clip,keepaspectratio]{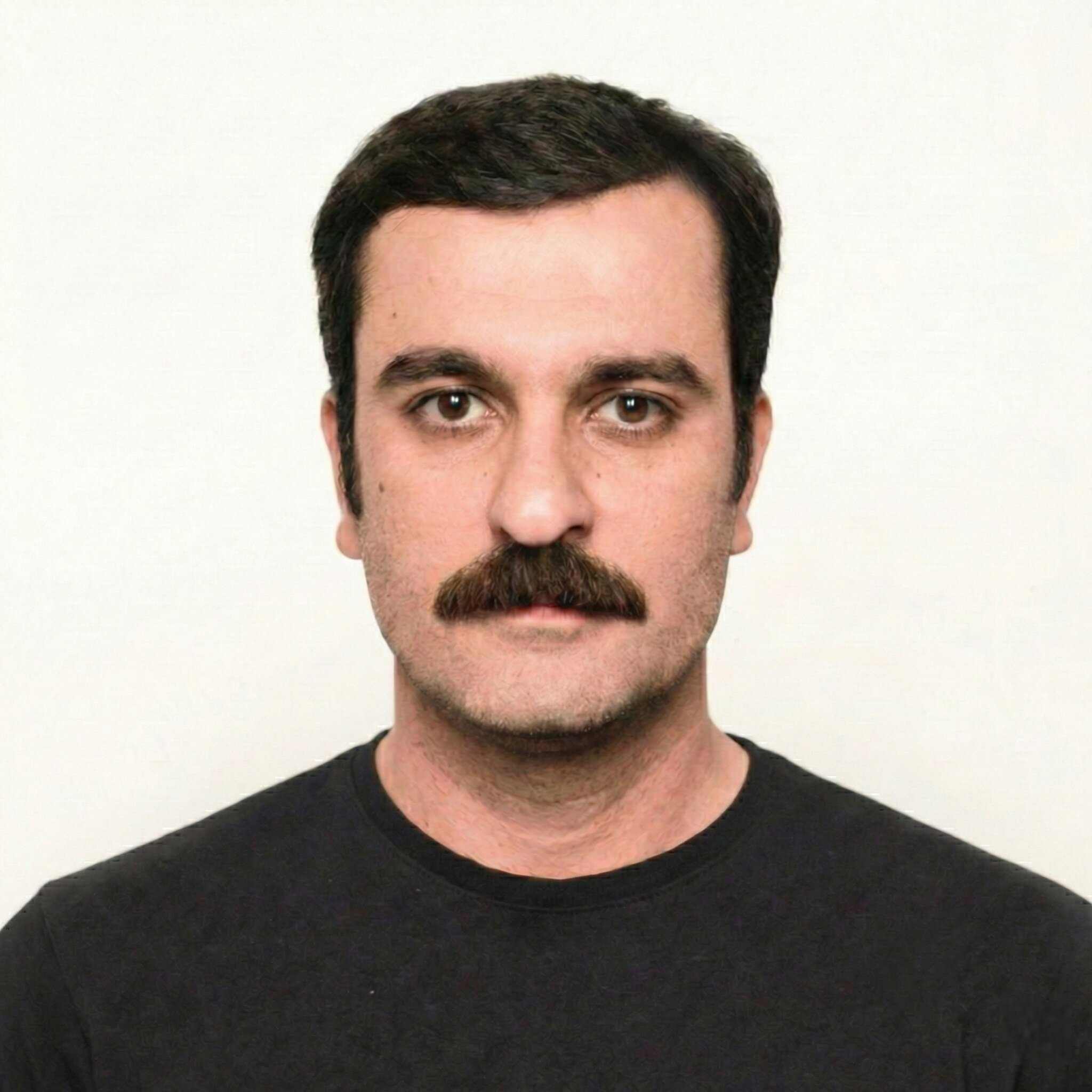}}]{Mohsen Ahmadzadeh}
received the B.Sc. degree in Electrical Engineering from the K. N. Toosi University of Technology, Tehran, Iran, in 2018, and the M.Sc. degree in Electronics from the University of Tehran, Tehran, Iran, in 2021. He is currently pursuing the Ph.D. degree in Electrical Engineering at KU Leuven, Belgium, where he is affiliated with the MICAS Research Group. His research interests include machine learning, reinforcement learning, large language models, and their applications to analog and mixed-signal integrated circuit design automation.
\end{IEEEbiography}

\begin{IEEEbiography}[{\includegraphics[width=1in,height=1.25in,clip,keepaspectratio]{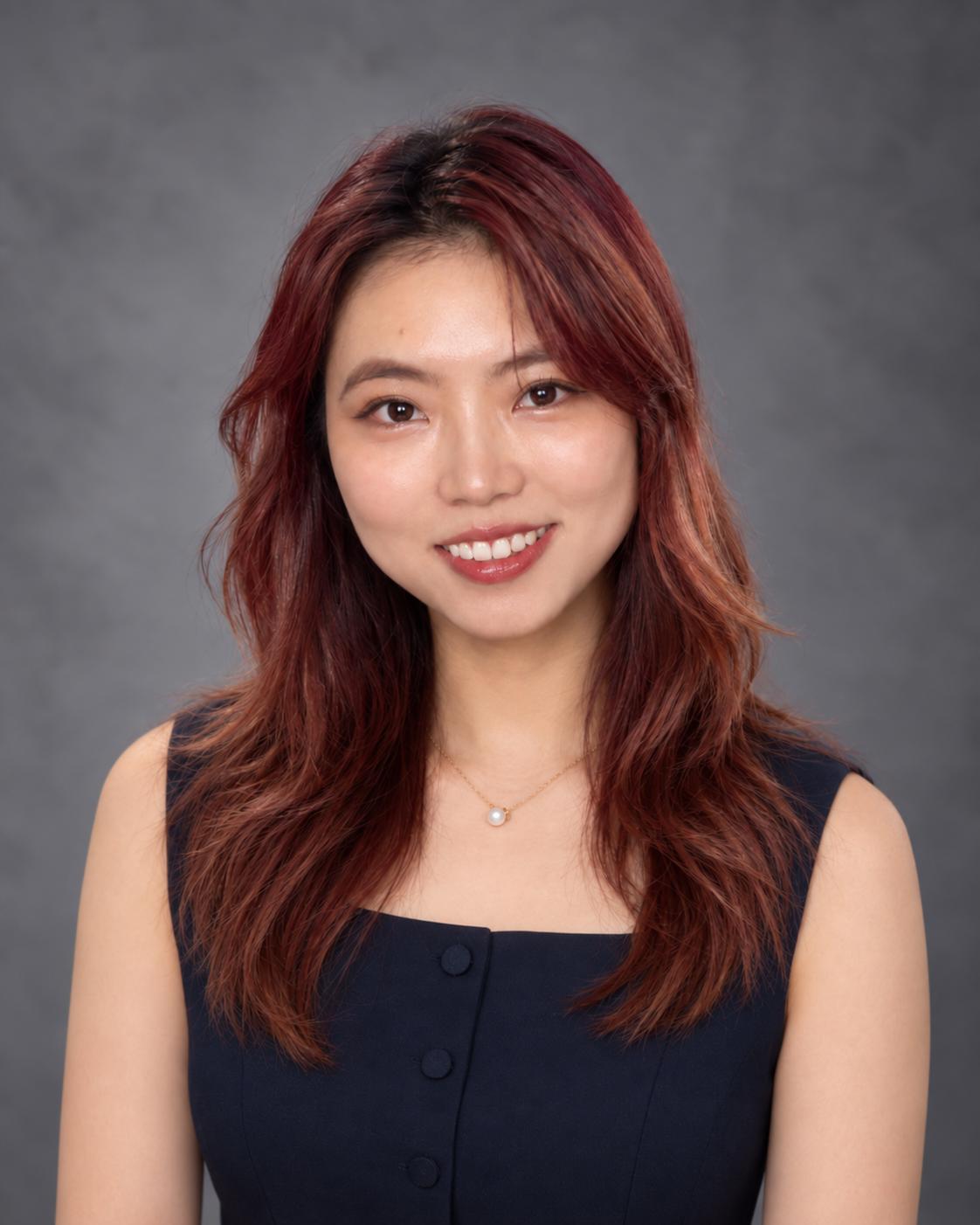}}]{Jiaqi Wang}
received the B.Sc. degree in Materials Engineering from Fudan University, Shanghai, China, in 2020, and the M.Sc. degree in Nanoscience, Nanotechnology and Nanoengineering from KU Leuven, Belgium, in 2022. She is currently pursuing the Ph.D. degree with the MICAS Group, KU Leuven, Leuven, Belgium. Her current research focuses on bridging the gap between advanced machine learning methods---including large language models, reinforcement learning, and graph neural networks---and analog/mixed-signal circuit design.
\end{IEEEbiography}

\vfill
\newpage

\begin{IEEEbiography}[{\includegraphics[width=1in,height=1.25in,clip,keepaspectratio]{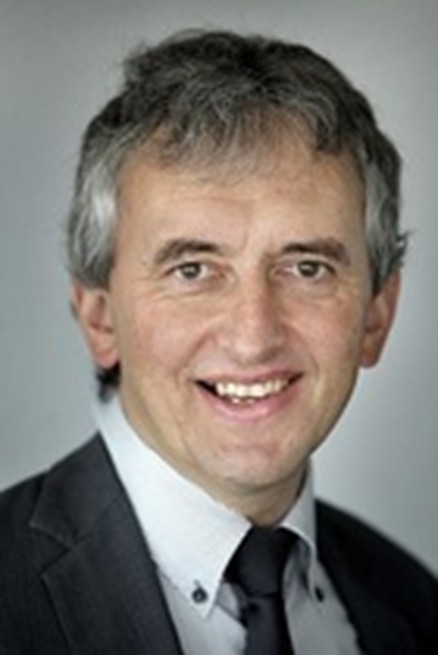}}]{Georges Gielen (Fellow, IEEE)}
received the M.Sc. and Ph.D. degrees in electrical engineering from Katholieke Universiteit (KU) Leuven, Leuven, Belgium, in 1986 and 1990, respectively. He has been a professor at KU Leuven since 1993 and is currently a Full Professor. His research interests are in the design of analog and mixed-signal integrated circuits, and in analog and mixed-signal CAD tools and design automation, including modeling, simulation, optimization and synthesis as well as testing. He is a frequently invited/keynote speaker/lecturer and coordinator/partner of several (academic and industrial) research projects in this area, including his ERC Advanced Grant AnalogCreate. He has (co-)authored 14 monograph books and more than 800 publications in edited book chapters, international journals and conference proceedings. He is a Fellow of the IEEE, and has been elected member of the Royal Flemish Academy of Belgium in the class of Technical Sciences as well as of the Academia Europaea. He is a 1997 Laureate of the Belgian Royal Academy of Sciences, Literature and Arts in the discipline of Engineering. He received the IEEE CAS Mac Van Valkenburg award in 2015 and the IEEE CAS Charles Desoer award in 2020, as well as the EDAA Achievement Award in 2021.
\end{IEEEbiography}

\vfill

\end{document}